%% file: main.tex
\PassOptionsToPackage{sort}{natbib}
\documentclass[acmtog,nonacm,pbalance]{acmart}
\acmJournal{TOG}
\acmYear{2027}
\acmDOI{}
\setcopyright{none}
\usepackage{booktabs}
\usepackage{amsmath}
\usepackage{graphicx}
\usepackage{tikz}
\usepackage{placeins}
\usepackage{float}
\newcommand{\method}{LumiOmini}

\newcommand{\E}{\mathbb{E}}
\newcommand{\R}{\mathbb{R}}

\DeclareRobustCommand{\titleending}{\ifdim\hsize>350pt\mbox{from a Single Image}\else from a Single Image\fi}
\begin{document}
\title[LumiOmini: Spatially-Grounded Interactive Lighting Editing for Indoor Images]{LumiOmini: Spatially-Grounded Interactive Lighting Editing for Indoor Images}
\author{Jiahao Niu}
\affiliation{%
  \institution{Sun Yat-sen University}
  \city{Guangzhou}
  \country{China}
}
\email{niujh@mail2.sysu.edu.cn}

\author{Xuankai Zhang}
\affiliation{%
  \institution{Sun Yat-sen University}
  \city{Guangzhou}
  \country{China}
}
\email{zhangxk53@mail2.sysu.edu.cn}

\input{sections/00_abstract}
\begin{teaserfigure}
\centering
\captionsetup{skip=2pt}
\includegraphics[width=\textwidth]{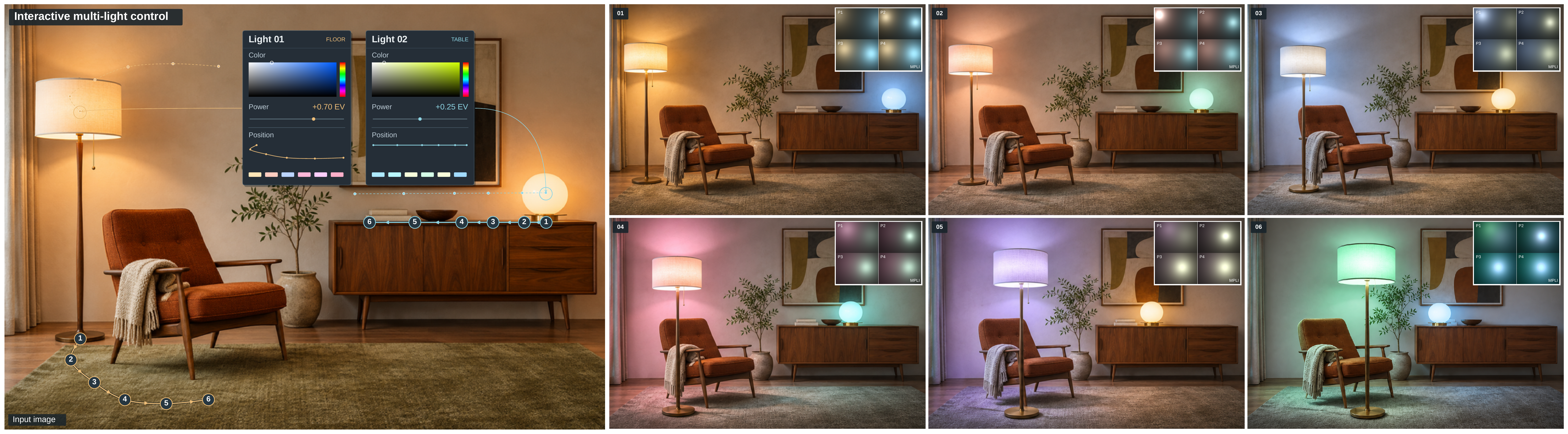}
\caption{\textbf{MPLI-driven interactive lighting editing from a single image.} \method{} provides an intuitive interface for freely manipulating indoor light sources along user-defined trajectories and independently adjusting their colors and intensities. Through a unified MPLI representation, multiple light sources can be controlled simultaneously, enabling continuous and compositional lighting edits with coherent illumination and scene appearance.}
\Description{An interactive multi-light layout editing workflow showing an input room with two light trajectories and six edited states with four-plane MPLI insets.}
\label{fig:teaser}
\end{teaserfigure}
\maketitle
\input{sections/01_introduction}
\input{sections/02_related_work}
\input{sections/03_method}

\input{sections/05_data}

\input{sections/07_experiments}
\input{sections/08_discussion}
\FloatBarrier
\bibliographystyle{ACM-Reference-Format}
\bibliography{references}
\end{document}

%% file: sections/00_abstract.tex
\begin{abstract}
Interactive lighting design requires direct and precise control over the spatial placement and photometric properties of light sources. However, existing image editing methods struggle to translate user-specified lighting adjustments into spatially coherent and consistent changes in scene appearance. We present \method{}, a unified framework for spatially grounded, interactive lighting editing from a single indoor image. At its core, \method{} employs Multi-Plane Light Irradiance (MPLI), a physically motivated representation that translates light position, color, and intensity into spatially structured illumination fields, providing a unified interface for continuous and compositional lighting control. To establish the correspondence between MPLI and illuminated scene appearance, we jointly train light-conditioned image generation and editing within a shared generative model. We further introduce MPLI-Aware Continuous Control Training, which incorporates consecutive lighting states, MPLI-guided noise initialization, and fixture-region supervision to improve control responsiveness and preserve fixture appearance across successive edits. To support learning and evaluation, we construct Lumi-64K, an indoor relighting dataset comprising paired lighting edits and continuous lighting trajectories across 64 indoor scenes, and introduce the Indoor Lighting Control Benchmark (ILCBench), covering both single-image editing and continuous control. Extensive experiments on ILCBench demonstrate the effectiveness of \method{} in spatially grounded lighting manipulation, achieving accurate control over light position, color, and intensity while maintaining visual fidelity and consistency across successive lighting adjustments.
\end{abstract}

%% file: sections/01_introduction.tex
\section{Introduction}
\label{sec:intro}
Lighting plays a fundamental role in shaping the appearance and atmosphere of indoor environments. Beyond adjusting the overall illumination, practical lighting design often requires direct manipulation of individual light sources. An interior designer, for example, may reposition a floor lamp, explore different emitted colors, and progressively adjust its intensity to achieve a desired lighting configuration. Such adjustments are inherently spatial, quantitative, and iterative, requiring not only the manipulation of individual fixtures but also coherent updates to their surrounding illumination. Given a single indoor photograph, an ideal lighting editing system should allow users to explore different lighting configurations through an intuitive and continuous control interface, as illustrated in Figure~\ref{fig:teaser}.

\begin{figure*}[!t]
\centering
\captionsetup{skip=2pt}
\begingroup\footnotesize
\newcommand{\proofpic}[1]{\includegraphics[width=99.25bp,height=66.16667bp]{figures/fig2/#1}}
\newcommand{\panelgap}{\hspace{1.5bp}}
\newcommand{\panelname}[1]{\makebox[99.25bp][c]{#1}}
\newcommand{\markedscene}[5]{%
\begin{tikzpicture}[x=1bp,y=-1bp]
\node[anchor=north west,inner sep=0pt,outer sep=0pt] at (0,0) {#1};
\definecolor{lampone}{HTML}{#2}\definecolor{lamptwo}{HTML}{#4}
\fill[black!82,rounded corners=.9bp] (1,1) rectangle (65,12.35);
\filldraw[fill=lampone,draw=white,line width=.23bp] (4.2,4.3) circle[radius=1.48bp];
\filldraw[fill=lamptwo,draw=white,line width=.23bp] (4.2,9.15) circle[radius=1.48bp];
\tikzset{evtext/.style={anchor=west,inner sep=0pt,text=white,font=\sffamily\bfseries\fontsize{4.6}{5}\selectfont}}
\node[evtext] at (7,4.3) {L1~~A$\rightarrow$B~~\##2~~+#3 EV};
\node[evtext] at (7,9.15) {L2~~1$\rightarrow$2~~\##4~~+#5 EV};
\end{tikzpicture}}
\newcommand{\modelrow}[2]{\par\nointerlineskip\vspace{1pt}%
\hbox to \linewidth{\hss\panelname{Input}\panelgap\panelname{#1}\panelgap\panelname{#2}\panelgap\panelname{\textbf{Ours}}\panelgap\panelname{Ground Truth}\hss}\par}
\noindent\hbox to \linewidth{\hss\markedscene{\proofpic{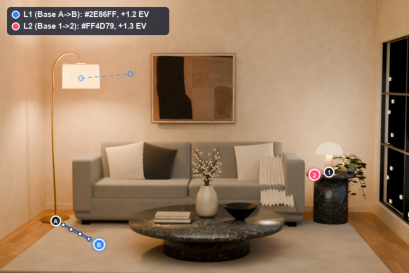}}{2E86FF}{1.20}{FF4D79}{1.30}\panelgap\proofpic{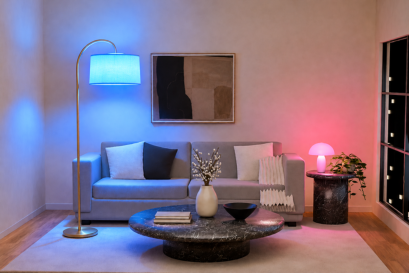}\panelgap\proofpic{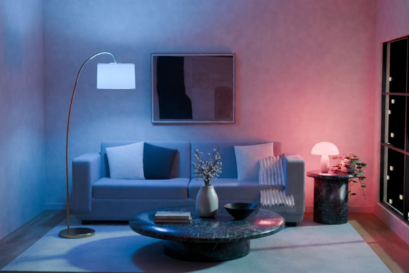}\panelgap\proofpic{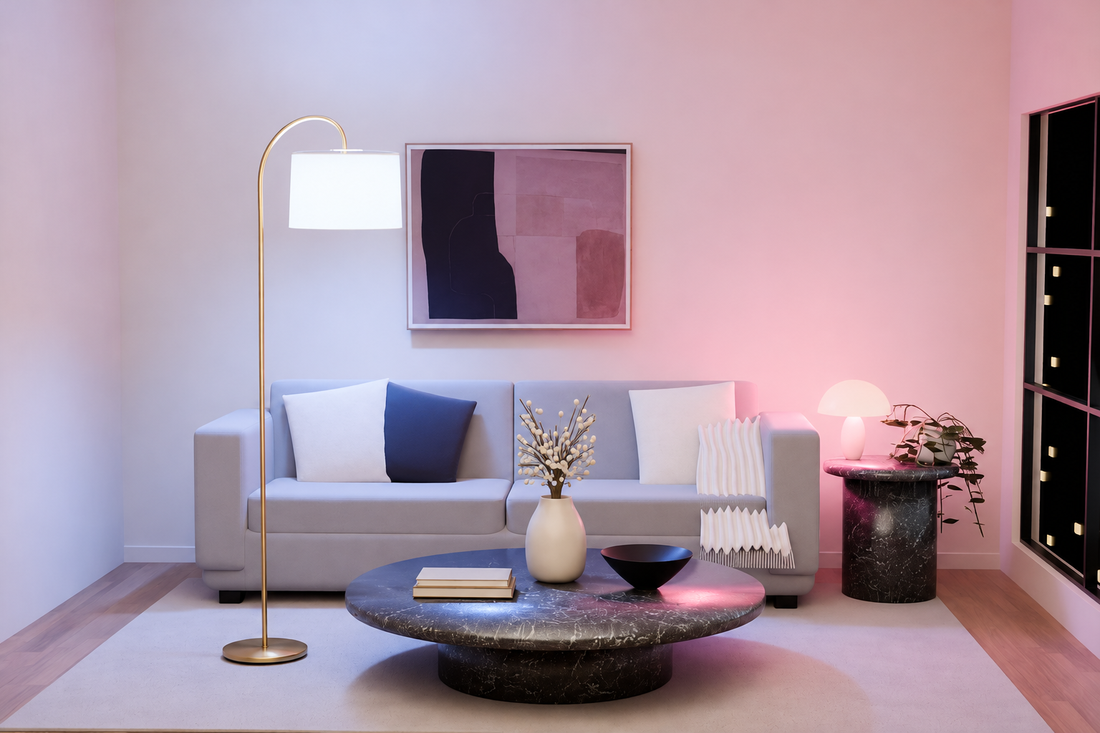}\panelgap\proofpic{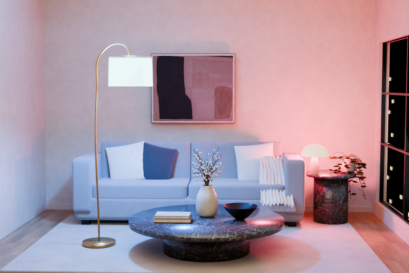}\hss}
\par
\nointerlineskip\vspace{1.5bp}
\hbox to \linewidth{\hss\markedscene{\input{figures/fig2/dining_grid.tex}}{91B9FF}{0.90}{FFBD83}{0.55}\panelgap\proofpic{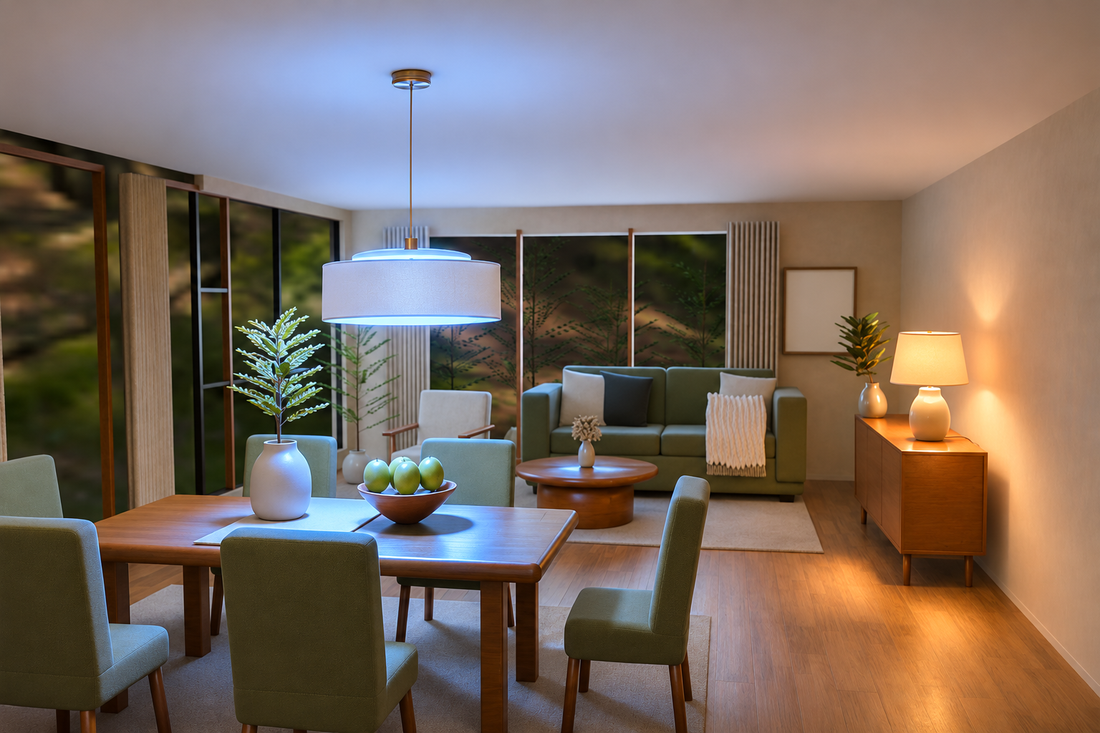}\panelgap\proofpic{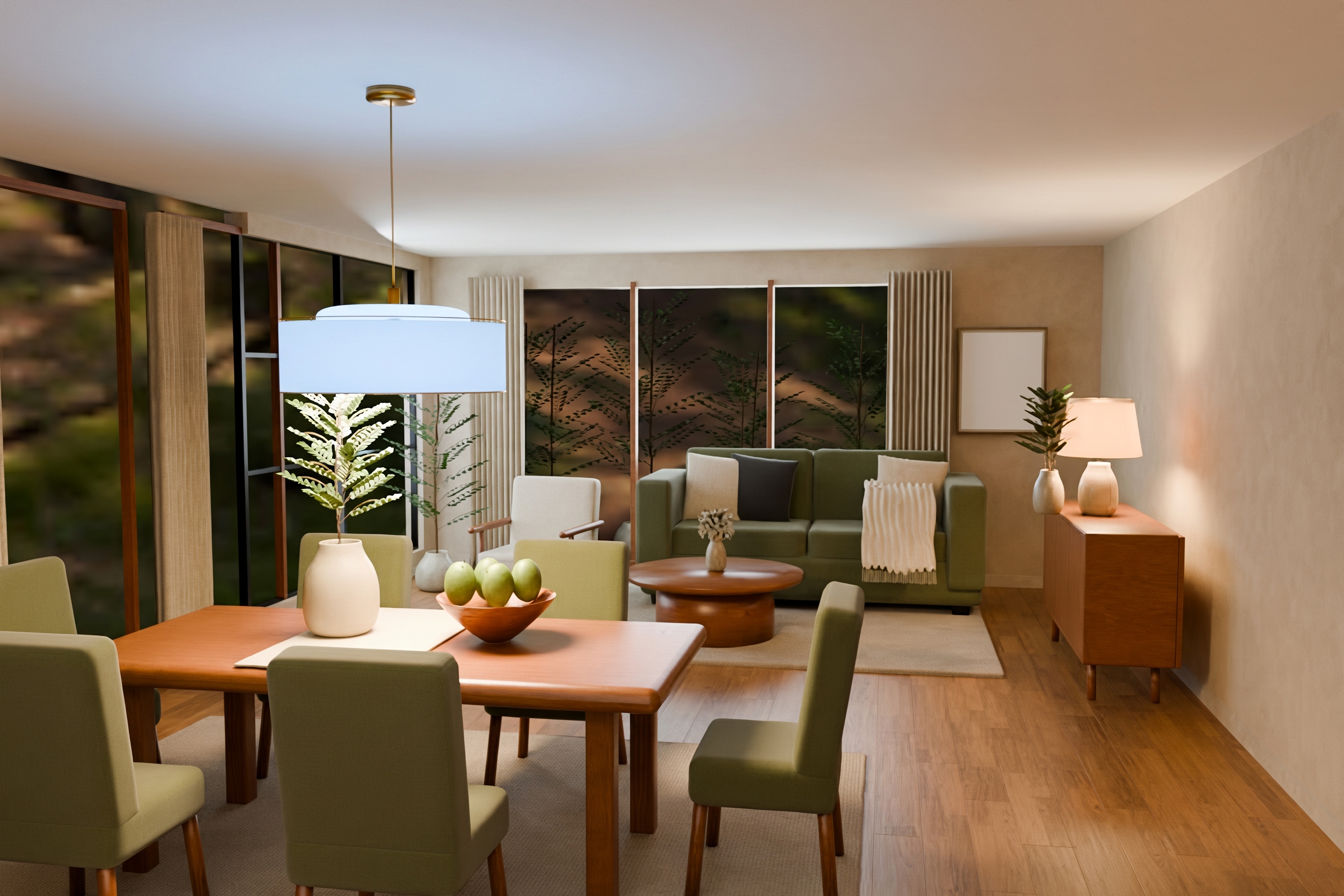}\panelgap\proofpic{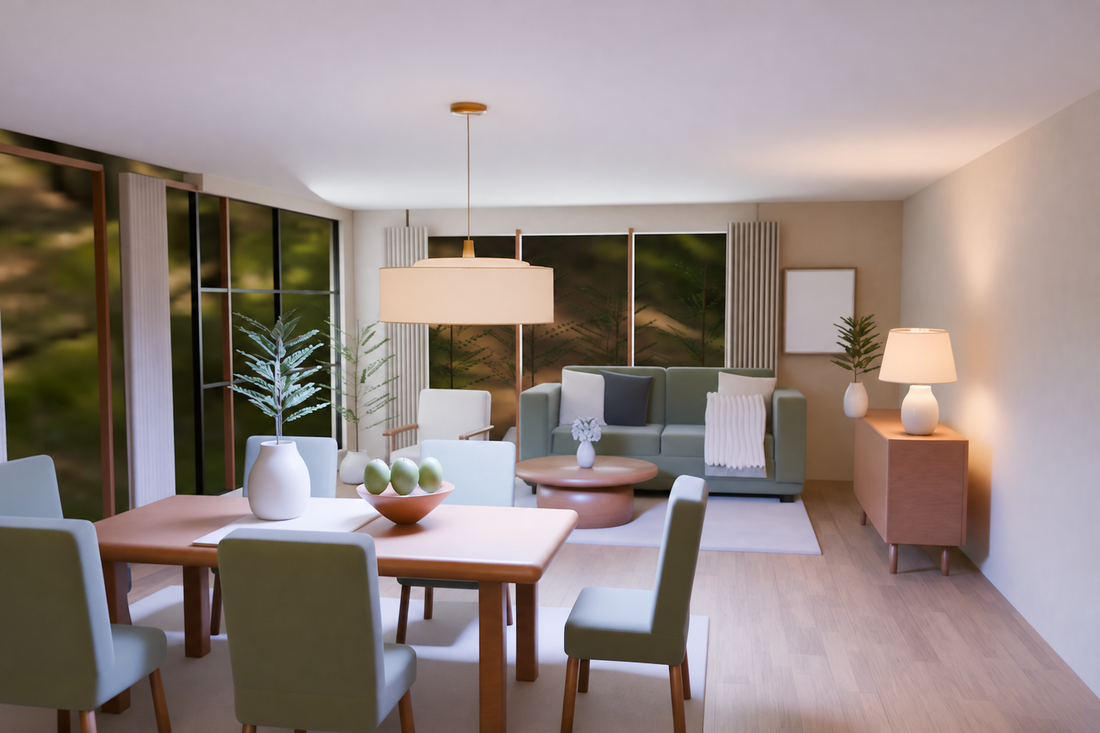}\panelgap\proofpic{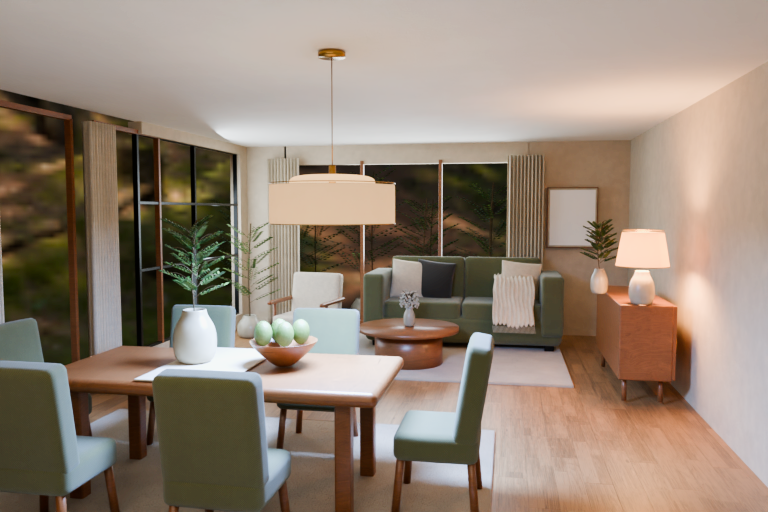}\hss}
\modelrow{GPT Image 2}{Nano Banana 3}
\endgroup
\caption{\textbf{Qualitative comparison on compositional multi-light editing.} We compare \method{} with editors labeled GPT Image 2~\cite{openai2026images} and Nano Banana 3~\cite{google2026nanobanana3} on a qualitative extension of ILCBench, where multiple light sources are jointly manipulated in position, color, and intensity. The same lighting specifications are conveyed through numerical prompts for the general-purpose editors and MPLI fields for \method{}. Arrows indicate prescribed displacements. The loft uses GPT Image 2 and Nano Banana Pro (Gemini 3 Pro Image)~\cite{google2025nanobananapro};  Complete prompts and comparison details are provided in Supplementary Sec.~12.}
\label{fig:intro_vlm_comparison}
\end{figure*}

Recent advances in generative image editing have enabled flexible manipulation of scene illumination through natural language~\cite{brooks2023instructpix2pix,magar2025lightlab,zhou2026lightmover}. However, language-based interfaces primarily describe intended visual changes without explicitly encoding the spatial relationships between light sources and scene geometry. This limitation becomes particularly pronounced in compositional lighting editing, where multiple light sources must be manipulated independently while their illumination effects interact within a shared environment. As illustrated in Figure~\ref{fig:intro_vlm_comparison}, general-purpose image editors from OpenAI and Google~\cite{openai2026images,google2025geminiimages} exhibit discrepancies in spatial placement and illumination distribution, even when provided with detailed numerical specifications of light positions, colors, and intensities. These observations motivate a spatially grounded control representation that explicitly couples user-specified lighting parameters with their effects on scene appearance.

To move beyond implicit language-based control, recent specialized lighting editing methods have introduced increasingly structured lighting representations. LightLab~\cite{magar2025lightlab} exploits the superposition of light contributions to enable parameterized control of light color and intensity. LightMover~\cite{zhou2026lightmover} extends photometric manipulation to spatial relocation by leveraging fixture masks and a video diffusion prior. RelightMaster and LiveLight~\cite{bian2025relightmaster,ma2026livelight} further demonstrate the effectiveness of multi-plane lighting representations in conditioning generative models for controllable video relighting. Despite these advances, directly manipulating existing light fixtures in a single indoor image while jointly supporting spatial relocation, photometric adjustment, and consistent responses to successive control states remains challenging. Addressing this problem requires not only a unified representation that captures the spatial effects of lighting changes, but also a generative model that responds accurately and consistently to variations in this representation.

In this work, we present \method{}, a unified framework for spatially grounded, interactive lighting editing from a single indoor image. Using scene depth and camera intrinsics estimated by Depth Anything 3~\cite{lin2025da3}, we lift image-space controls into camera space and encode light position, color, and intensity through Multi-Plane Light Irradiance (MPLI). This physically motivated representation provides a unified interface for spatial, photometric, and compositional lighting control. We jointly train MPLI-conditioned generation and editing to establish the correspondence between illumination fields and scene appearance and to translate field variations into image transformations.

To support continuous interaction, we further introduce \emph{MPLI-Aware Continuous Control Training}, which extends single-frame supervision to three consecutive lighting states. MPLI-guided noise initialization encodes the requested lighting changes in the initial noise distribution, while fixture-region supervision mitigates appearance drift across successive edits. Together, these designs improve control responsiveness and consistency during interactive lighting manipulation.

To support training and evaluation, we construct \textbf{Lumi-64K}, a 192-spp indoor relighting dataset spanning 64 indoor scenes with 43,960 paired source--target lighting entries and 63,540 unified generation and editing tasks (supplemented by multi-light, wide-EV, and selective on/off extensions), and introduce the \textbf{Indoor Lighting Control Benchmark (ILCBench)}. Covering 330 trajectories across seven held-out scenes, ILCBench evaluates individual edits and successive lighting adjustments through ILCBench-Edit and ILCBench-Continuous, respectively. Extensive experiments demonstrate accurate spatial and photometric control, high visual fidelity, and consistent responses across successive lighting adjustments.

In summary, our contributions are threefold:
\begin{itemize}
\item We present \method{}, a unified framework for spatially grounded, interactive lighting editing from a single indoor image. By learning MPLI conditioning through joint generation and editing, our framework enables intuitive and compositional manipulation of light positions, colors, and intensities within a shared spatial control interface.
\item We introduce MPLI-Aware Continuous Control Training, which integrates consecutive lighting state supervision, MPLI-guided noise initialization, and fixture-region supervision to improve control responsiveness and preserve fixture appearance across successive lighting adjustments.
\item We construct Lumi-64K, an indoor relighting dataset comprising paired lighting edits and continuous lighting trajectories across 64 indoor scenes, and introduce ILCBench, a benchmark for systematically evaluating lighting control accuracy, visual fidelity, and consistency across successive lighting adjustments.
\end{itemize}

\begin{figure*}[t]
\centering
\captionsetup{skip=2pt}
\includegraphics[width=\textwidth]{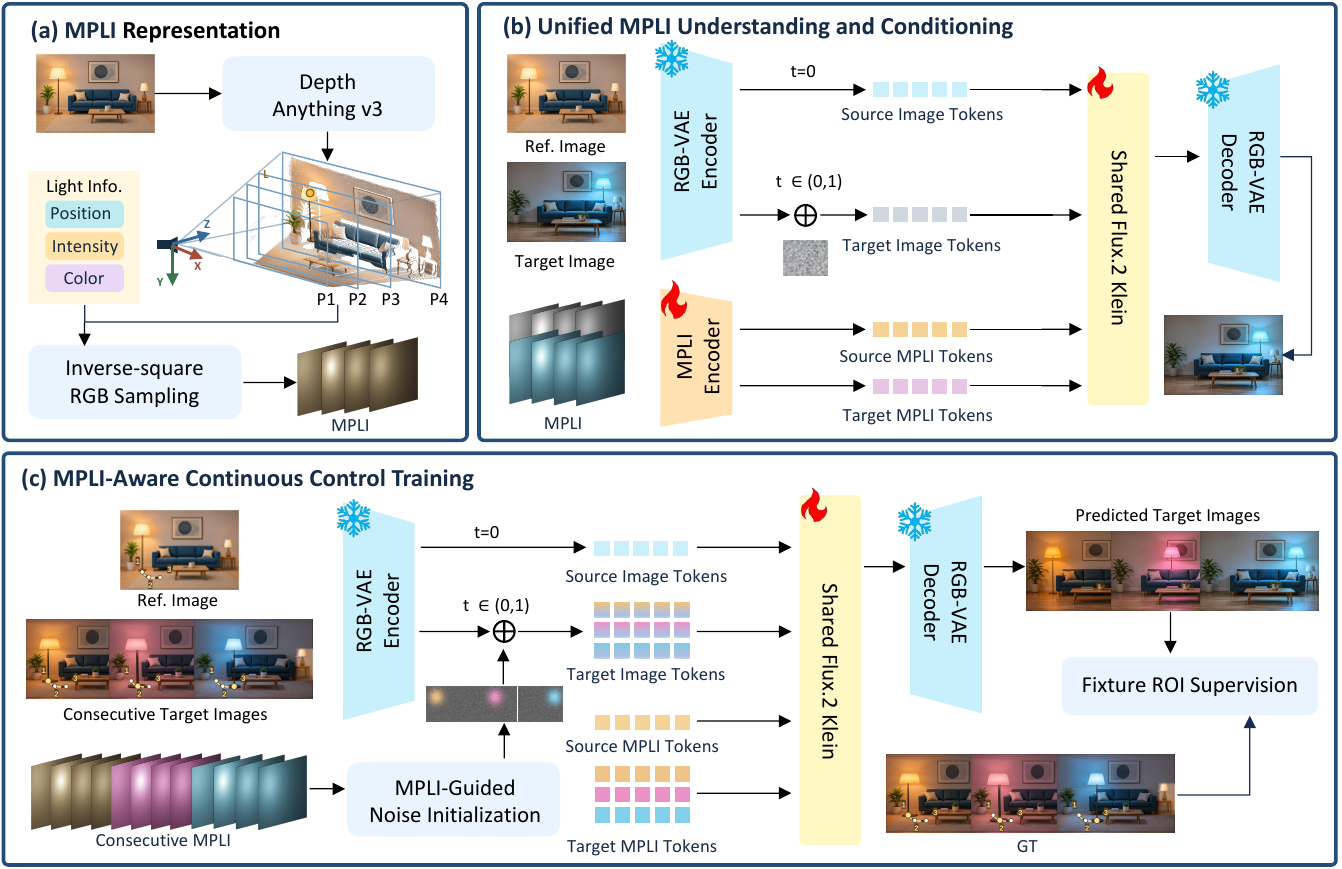}
\caption{\textbf{Overview of the training framework.} (a) Spatially grounded MPLI encodes light position, color, and intensity using source-image geometry. (b) Unified MPLI-conditioned generation and editing establishes field-to-appearance correspondence through a shared MPLI encoder and denoising transformer. (c) MPLI-Aware Continuous Control Training refines the editing model through field-dependent initialization, consecutive-state supervision, and fixture-region supervision.}
\Description{Three components: depth-grounded MPLI representation, unified field-conditioned generation and editing, and continuous-control refinement.}
\label{fig:pipeline}
\end{figure*}

\begin{figure*}[t]
\centering
\captionsetup{skip=2pt}
\includegraphics[width=\textwidth,trim=4bp 4bp 4bp 4bp,clip]{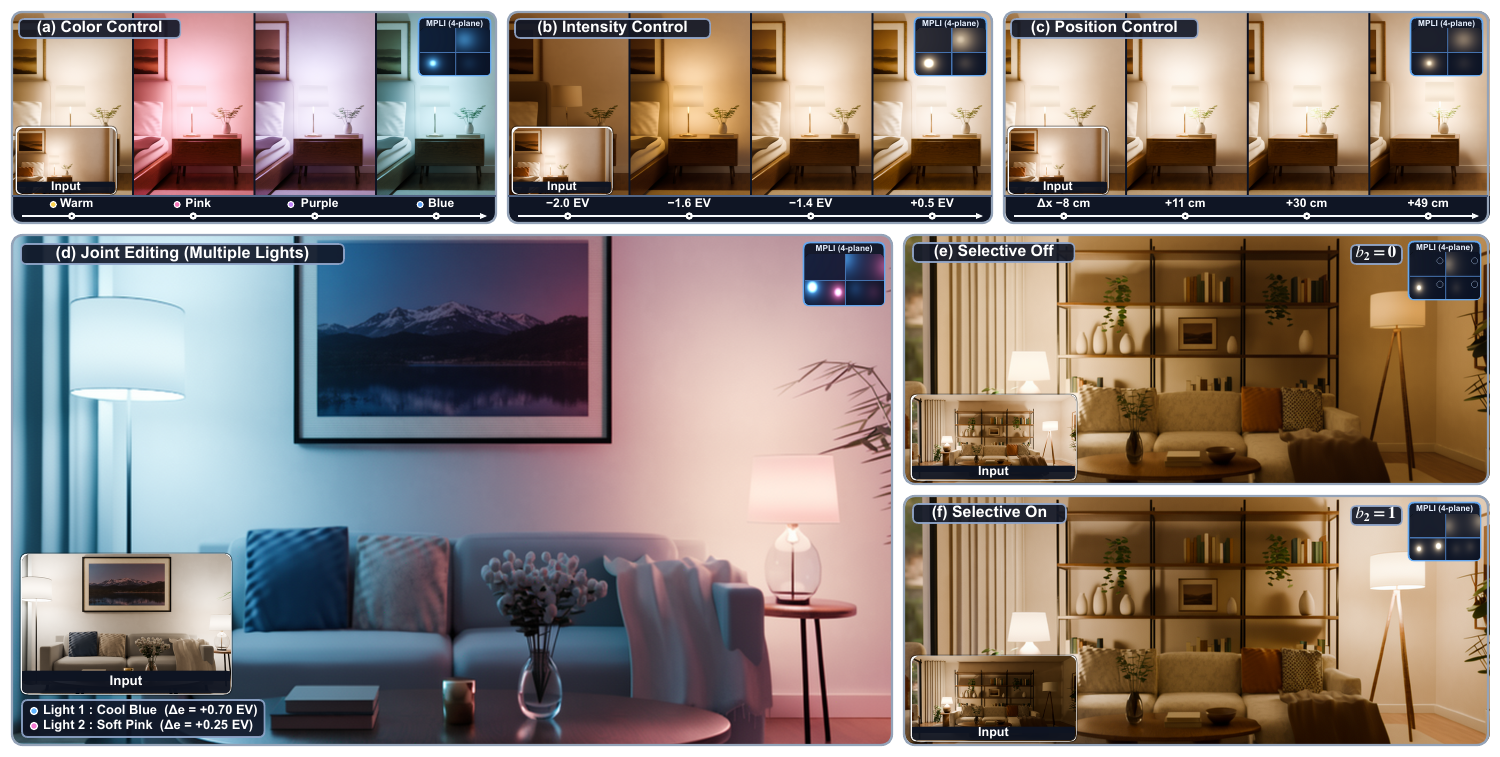}
\caption{\textbf{Versatile lighting control with MPLI.} (a--c) Continuous single-light control enables progressive adjustments of light color, intensity, and position. (d--f) Compositional multi-light control supports simultaneous manipulation of multiple fixtures and selective activation or deactivation of individual lights. All editing operations are expressed through the same spatially grounded MPLI representation, with corresponding target fields visualized in the insets.}
\Description{Original editing results illustrating continuous color, intensity, and position adjustments, joint editing, selective off, and selective on.}
\label{fig:mpli_control}
\end{figure*}

%% file: figures/fig2/dining_grid.tex
\resizebox{99.25bp}{66.16667bp}{%
\begin{tikzpicture}[x=1pt,y=-1pt]
\definecolor{shade}{HTML}{272937}
\definecolor{cool}{HTML}{91B9FF}
\definecolor{warm}{HTML}{FFBD83}
\node[inner sep=0pt,anchor=north west] at (0,0) {\includegraphics[width=768pt,height=512pt]{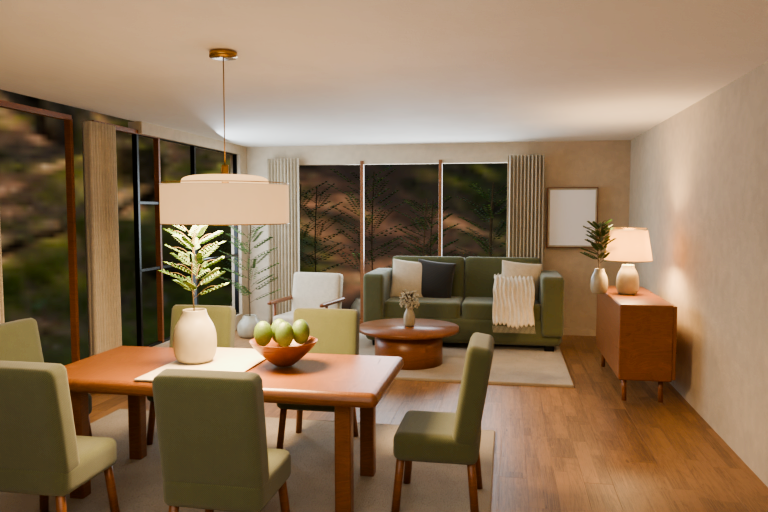}};
\path[use as bounding box] (0,0) rectangle (768,512);
\draw[shade,line width=7pt] (226,204)--(315,204);
\draw[cool,line width=3.6pt] (226,204)--(310,204);
\filldraw[fill=cool,draw=shade,line width=1pt] (307,197)--(319,204)--(307,211)--cycle;
\foreach \lampX in {247,268,289}{\filldraw[draw=shade,line width=1.5pt,fill=white] (\lampX,204) circle[radius=3.5pt];}
\tikzset{dotmark/.style={circle,draw=white,line width=2.5pt,inner sep=0pt,minimum size=19pt,font=\sffamily\bfseries\fontsize{11}{12}\selectfont}}
\node[dotmark,fill=shade,text=white] at (226,204) {A};
\node[dotmark,fill=shade,text=white] at (627,294) {1};
\fill[cool,opacity=.45] (332,204) circle[radius=15pt];
\fill[warm,opacity=.45] (641,304) circle[radius=15pt];
\node[dotmark,fill=cool,text=shade] at (332,204) {B};
\node[dotmark,fill=warm,text=shade] at (641,304) {2};
\end{tikzpicture}}%

%% file: sections/02_related_work.tex
\section{Related Work}
\label{sec:related}
\paragraph{Single-image relighting and light editing.}
Image-based relighting has evolved from transferring illumination and specifying local lighting effects~\cite{xing2025luminet,choi2024scribblelight} toward physically parameterized manipulation. Such control can be achieved through intrinsic scene decomposition~\cite{careaga2025physical,wang2025materialist} or the separation and recombination of individual light contributions~\cite{magar2025lightlab,liang2026luxremix}. Beyond photometric adjustments, video priors enable spatial object relocation~\cite{yu2025objectmover} and its extension to light editing~\cite{zhou2026lightmover}. Our focus is the unified, compositional control of visible fixtures and their illumination across successive lighting states.

\paragraph{Spatially grounded lighting representations.}
Geometry-aware illumination conditions, such as shading and radiance maps~\cite{kocsis2024lightit,zeng2024dilightnet}, provide generative models with explicit spatial lighting cues. Multi-plane representations further encode depth-dependent lighting variations for video relighting~\cite{bian2025relightmaster,ma2026livelight}. Building on this representation and recent advances in image-based geometry estimation~\cite{wang2025vggt,lin2025da3}, we construct source and target irradiance fields in a shared camera frame and learn to translate their variations into fixture and illumination changes without explicitly reconstructing full light transport.

\paragraph{Unified conditional generation and editing.}
Beyond instruction-based editing~\cite{brooks2023instructpix2pix} and auxiliary spatial conditioning~\cite{zhang2023controlnet}, diffusion transformers increasingly integrate heterogeneous conditions within a shared architecture~\cite{tan2025ominicontrol,tan2025ominicontrol2,wang2025unicombine}. Unified generation and editing~\cite{wu2025omnigen2,qwenreport}, particularly with shared numerical controls~\cite{xie2026paintanything}, motivates learning a common lighting representation across both tasks. Unlike conversational interfaces~\cite{openai2026images,google2025geminiimages}, we explicitly encode the spatial effects of lighting changes. Built on FLUX.2~\cite{bfl2026klein} with flow matching~\cite{lipman2023flowmatching} and LoRA~\cite{hu2022lora}, our model couples field-to-appearance learning with source-conditioned editing.

\paragraph{Continuous and interactive editing.}
Continuous visual manipulation can exploit graded semantic controls~\cite{zarei2025slideredit} or temporal priors from video generation~\cite{wanreport,cosmos25report,bharadwaj2025genlit}. Interactive video relighting further improves temporal and geometric coherence through rolling-window generation and trajectory-aware conditioning~\cite{ma2026livelight,peng2026lightctrl}. However, temporal coherence and perceptual similarity~\cite{zhang2018lpips} alone do not ensure adherence to quantitative lighting requests. We instead refine a single-image editor to respond consistently to successive spatial and photometric controls under fixed-source conditioning.

%% file: sections/03_method.tex
\section{Method}
\label{sec:method}
Given a source indoor image $I_s$ and a prescribed lighting state $q$, our objective is to synthesize an image $I_q$ that reflects the requested spatial and photometric changes while preserving unaffected scene content. We formulate this task through a spatial lighting representation and a corresponding training framework (Section~\ref{sec:training}), supported by structured rendering supervision from Lumi-64K (Section~\ref{sec:data}).

\subsection{Training Framework}
\label{sec:training}
As illustrated in Figure~\ref{fig:pipeline}, our framework comprises three components: a spatially grounded MPLI representation, unified MPLI-conditioned generation and editing, and MPLI-Aware Continuous Control Training. These components respectively encode explicit lighting specifications, establish their correspondence with scene appearance, and refine responses to successive control states. We adopt a pretrained diffusion transformer with a frozen RGB variational autoencoder (VAE), a trainable MPLI encoder, and low-rank adaptation (LoRA) of the denoiser.

\subsubsection{Spatially Grounded MPLI Representation}
\label{sec:mpli}
To couple explicit lighting specifications with scene geometry, we employ Multi-Plane Light Irradiance (MPLI), building on multi-plane lighting conditioning~\cite{bian2025relightmaster,ma2026livelight}. Given $I_s$, we obtain depth $D$ and camera intrinsics $K$ using the frozen pretrained Depth Anything 3 (DA3) model~\cite{lin2025da3}; the synthetic-data camera convention is specified in Section~\ref{sec:data}. For a pixel $\mathbf u=(u,v)^\top$ with homogeneous coordinates $\widetilde{\mathbf u}=(u,v,1)^\top$, its camera-space position is obtained by back-projection:
\begin{equation}
 \mathbf X(\mathbf u)=D(\mathbf u)K^{-1}\widetilde{\mathbf u}.
 \label{eq:backprojection}
\end{equation}
The resulting coordinates establish a common spatial reference for the source fixture position $\mathbf p_s$ and subsequent manipulations. A target lighting state is parameterized as $q=(\mathbf p_q,e_q,\mathbf c_q)$, where $\mathbf p_q\in\R^3$ is the target position, $e_q$ is the relative exposure adjustment, and $\mathbf c_q$ is the normalized RGB chromaticity. Both lateral and depth-wise relocation are expressed in this coordinate system.

\paragraph{Multi-plane illumination field.}
We discretize the analytic illumination field on four camera-aligned planes. Let $d_k$ denote the depth of plane $k$ and $\mathbf x_k(\mathbf u)=d_kK^{-1}\widetilde{\mathbf u}$ its sampling location. Under inverse-square attenuation, MPLI is defined as
\begin{equation}
 \begin{aligned}
 F_k(\mathbf u;q)&=\frac{2^{e_q}\mathbf c_q}{\max(\|\mathbf x_k(\mathbf u)-\mathbf p_q\|_2^2,\epsilon_d^2)},\\
 F(q)&=[F_1,F_2,F_3,F_4]\in\R^{H\times W\times12}.
 \end{aligned}
 \label{eq:field}
\end{equation}
The plane depths correspond to the $\{0.15,0.35,0.65,0.85\}$ quantiles of source depth, with RGB channels concatenated in depth order. The distance floor $\epsilon_d=0.02$ ensures numerical stability in the estimated camera-space units. Spatial displacement induces depth-dependent field variations, exposure scales the field amplitude, and chromaticity determines its relative RGB channel amplitudes. The field is a physically motivated prior for unoccluded inverse-square attenuation; visibility, material response, and indirect illumination are learned from paired image supervision. \paragraph{Compositional multi-light control.}
For $L$ registered fixtures, let $q_{i,a}$ denote the parameters of light $i$ and $b_{i,a}\in\{0,1\}$ its activation state, where $a\in\{s,q\}$ indexes the source and requested lighting states. We aggregate their contributions on the same camera-aligned planes:
\begin{equation}
 F_a=\sum_{i=1}^{L}b_{i,a}F(q_{i,a}),\qquad a\in\{s,q\}.
 \label{eq:multilight}
\end{equation}
Joint editing changes multiple contributions, whereas selective editing retains those of unedited lights. Setting $b_{i,q}=0$ removes an active light's field; switching from $b_{i,s}=0$ to $b_{i,q}=1$ adds the requested field of an inactive fixture. Both operations retain the fixture itself. Summation precedes normalization, without averaging over lights, retaining a fixed 12-channel representation. This permits compositional conditioning without architectural changes.

Figure~\ref{fig:mpli_control} illustrates the versatility of MPLI in supporting continuous single-light manipulation, compositional multi-light editing, and selective light activation within a unified spatial control interface.

\paragraph{Source--target conditioning.}
We adopt an asymmetric convention: each active source light contributes a unit-white field at its source position, while its target contribution encodes the requested position, relative gain, and normalized chromaticity. Unedited contributions retain their source reference. This avoids absolute source power estimation from a single image. Before encoding, we apply logarithmic scaling and fixed channel-wise normalization to the aggregate fields:
\begin{equation}
 \mathcal N(F)_j=\frac{\log(1+F_j/a)-\mu_j}{s_j}.
 \label{eq:normalization}
\end{equation}
The parameters $a$, $\mu_j$, and $s_j$ are fixed from the training set, preserving relative intensity variations across control states.

\subsubsection{Unified MPLI-Conditioned Generation and Editing}
\label{sec:unified}
Effective spatial conditioning requires a correspondence between illumination fields and image appearance. Editing-only optimization may favor reliance on the source RGB image over explicit lighting conditions. We therefore jointly optimize MPLI-conditioned generation and editing. Generation predicts scene appearance from the observed field without a source RGB input, whereas editing learns the image transformations induced by a prescribed field variation. Both tasks share a denoising transformer and an MPLI encoder $E_\phi$, adapted from the RGB VAE encoder to accept 12 channels.

\paragraph{Unified spatial conditioning.}
Let $V$ denote the frozen RGB VAE encoder. For notational simplicity, $E_\phi(F)$ denotes encoding of the normalized field $\mathcal N(F)$. We represent the source lighting state and requested variation as
\begin{equation}
 \begin{aligned}
 c_s&=E_\phi(F_s)+r_s,\\
 c_\Delta&=E_\phi(F_q)-E_\phi(F_s)+r_\Delta,
 \end{aligned}
 \label{eq:conditions}
\end{equation}
where learnable role embeddings $r_s$ and $r_\Delta$ distinguish the source state from the requested transformation. The difference is computed in a shared encoded feature space, with multi-light fields aggregated before encoding. The unified token layout is
\begin{equation}
 \begin{aligned}
 \text{generation: }&[z_\sigma,E_\phi(F_q)+r_g],\\
 \text{editing: }&[z_\sigma,V(I_s),c_s,c_\Delta].
 \end{aligned}
 \label{eq:tokenlayout}
\end{equation}
Here $z_\sigma$ is the noisy target latent, $r_g$ identifies generation conditioning, and brackets denote token concatenation. Four-dimensional rotary position identifiers distinguish spatial coordinates and token roles. Flow-velocity supervision is restricted to the target latent segment.

\paragraph{Unified flow-matching objective.}
Both tasks adopt flow matching~\cite{lipman2023flowmatching}. Given the target latent $z_0=V(I_q)$, Gaussian noise $\eta\sim\mathcal N(0,I)$, noise level $\sigma$, and task-specific conditioning $c$, we define
\begin{equation}
 \begin{aligned}
 z_\sigma&=(1-\sigma)z_0+\sigma\eta,\\
 \mathcal L_{\rm FM}&=\E\|v_\theta(z_\sigma,\sigma;c)-(\eta-z_0)\|_2^2.
 \end{aligned}
 \label{eq:fm}
\end{equation}
Generation and editing samples are alternated during training. We jointly optimize the MPLI encoder and denoiser LoRA parameters, with the RGB VAE and pretrained backbone weights frozen. The resulting model initializes continuous-control refinement. Section~\ref{sec:ablation} describes the corresponding ablation protocol.

\begin{figure*}[!t]
\centering
\captionsetup{skip=2pt}
\includegraphics[width=\textwidth]{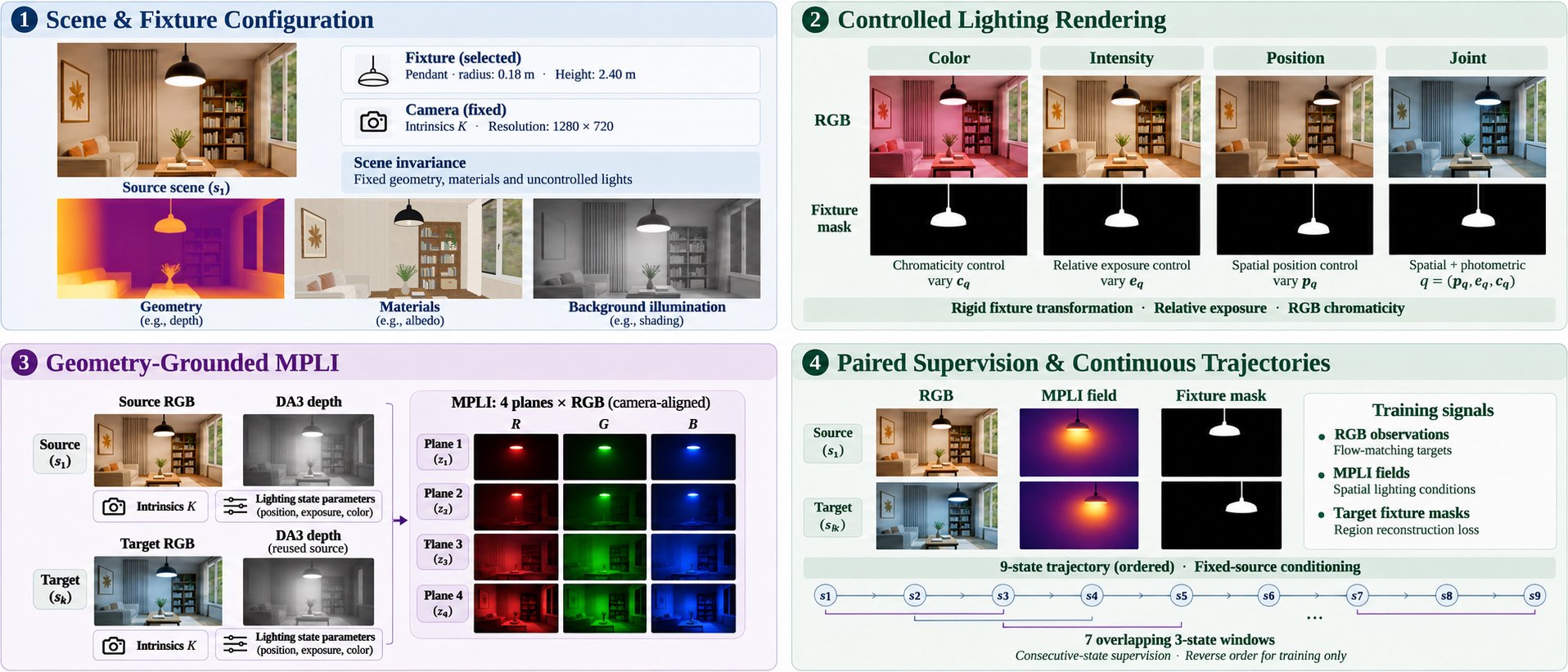}
\caption{\textbf{Lumi-64K data construction pipeline.} Schematic illustration of controlled indoor rendering, which produces RGB observations and fixture masks under prescribed spatial and photometric variations. Source-image geometry and lighting-state parameters define the corresponding MPLI fields. Paired observations and ordered trajectories provide supervision for unified generation and editing and continuous lighting control.}
\Description{Schematic of scene configuration, controlled rendering, geometry-grounded MPLI construction, paired supervision, and overlapping trajectory windows.}
\label{fig:data}
\end{figure*}

\input{sections/04_continuous}

%% file: sections/04_continuous.tex
\subsubsection{MPLI-Aware Continuous Control Training}
\label{sec:continuous}
Interactive lighting manipulation additionally requires consistent responses to successive control states: variations in prescribed lighting parameters should induce corresponding illumination changes without undesired fixture appearance drift. We refine the editing branch through MPLI-guided noise initialization, consecutive-state supervision, and auxiliary fixture-region supervision.

\paragraph{MPLI-guided noise initialization.}
We incorporate the requested field variation into the noise endpoint through a fixed conditioning pathway. Let $A$ denote area downsampling, $R\in\R^{32\times12}$ a fixed sign projection, and $P$ the latent packing operator. From the normalized source and target fields (aggregated for multiple lights), we compute
\begin{equation}
 h_q=P\!\left[\tanh\!\left(R\tanh\!\left(\frac{A[\mathcal N(F_q)-\mathcal N(F_s)]}{3}\right)\right)\right].
 \label{eq:mean}
\end{equation}
The bounded modulation $h_q$ encodes the requested spatial and photometric variation, complementing the learned token condition in Eq.~\eqref{eq:conditions}. The conditional noise endpoint is
\begin{equation}
 \eta_q=\eta+\alpha h_q,\qquad \alpha=0.2.
 \label{eq:endpoint}
\end{equation}
For $\eta\sim\mathcal N(0,I)$, the conditional endpoint follows $\mathcal N(\alpha h_q,I)$. We use this endpoint in both training and inference, yielding
\begin{equation}
 \begin{aligned}
 z_\sigma&=(1-\sigma)z_0+\sigma\eta_q,\\
 \mathcal L_{\rm FM}^{q}&=\E\|v_\theta(z_\sigma,\sigma;c_q)-(\eta_q-z_0)\|_2^2.
 \end{aligned}
 \label{eq:shiftedfm}
\end{equation}
Here $c_q$ denotes the editing conditions associated with state $q$.

\paragraph{Consecutive-state supervision.}
Each training window contains three consecutive lighting states. We sample correlated base noise,
\begin{equation}
 \eta_i=\sqrt\rho\,\eta_{\rm shared}+\sqrt{1-\rho}\,\xi_i,
 \quad \rho=0.8,
 \label{eq:correlation}
\end{equation}
where $\eta_{\rm shared}$ and $\xi_i$ are independent standard Gaussian samples. Each state receives its corresponding MPLI-dependent shift and is processed independently by the shared denoiser. Correlated stochastic initialization provides supervision over neighboring lighting states without modifying the single-image architecture.

\paragraph{Fixture-region supervision.}
To constrain undesired fixture appearance variations, we introduce auxiliary image-space supervision over the rendered target fixture region. An additional low-noise evaluation at $\sigma\in[0.1,0.4]$ estimates the clean latent and decoded RGB image:
\begin{equation}
 \widehat z_0=z_\sigma-\sigma v_\theta(z_\sigma,\sigma;c_q),
 \qquad \widehat I_0=V^{-1}(\widehat z_0).
\end{equation}
Let $M_q$ denote the rendered target fixture mask dilated by a $7\times7$ kernel. The normalized regional reconstruction loss is
\begin{equation}
 \mathcal L_{\rm ROI}=\E\frac{\|M_q\odot(\widehat I_0-I_q)\|_1}{3\sum_{u,v}M_q(u,v)+\varepsilon}.
 \label{eq:roi}
\end{equation}
The frozen RGB VAE decoder remains differentiable, enabling gradients from the regional loss to propagate to the denoiser.

\paragraph{Training objective and inference.}
The overall objective is
\begin{equation}
 \mathcal L_{\rm continuous}=\mathcal L_{\rm FM}^{q}+0.05\mathcal L_{\rm ROI}.
 \label{eq:total}
\end{equation}
Flow matching supervises the prescribed lighting transformation, while the regional objective constrains fixture appearance. During this stage, the MPLI encoder remains frozen and only the denoiser LoRA parameters are optimized.

At inference, each requested state is synthesized from a fixed source image using its corresponding MPLI condition and field-dependent endpoint. A common base Gaussian is retained throughout a trajectory to reduce stochastic appearance variation. This fixed-source formulation permits revisiting lighting states without recursive image feedback. Multi-light requests update selected parameters and activation states while retaining unedited contributions and the original source reference. Target images and masks are required only during training.

%% file: sections/05_data.tex
\subsection{Lumi-64K Dataset Construction}
\label{sec:data}
Lumi-64K provides structured supervision linking explicit lighting specifications to corresponding scene appearance. As illustrated in Figure~\ref{fig:data}, we integrate controlled indoor rendering with geometry-grounded MPLI construction to obtain paired lighting edits and ordered lighting trajectories.

\paragraph{Scene and fixture configuration.}
We use indoor scenes with existing fixtures and augment them with additional fixture assets. For each source configuration, camera parameters, room geometry, materials, and background illumination remain fixed. Spatial relocation rigidly transforms the selected fixture and its associated emitters, preserving fixture geometry and materials while leaving uncontrolled lights unchanged.

\paragraph{Controlled lighting rendering.}
We render matched source--target observations for lateral and depth-wise relocation, relative exposure, chromaticity, and joint controls. Each target state is associated with an RGB observation, fixture mask, and lighting-state metadata. Full-image supervision captures scene-wide illumination variations, while fixture masks provide localized appearance supervision. Geometry, camera, radiometric, and visibility checks validate the correspondence between requested controls and rendered targets.

\paragraph{Geometry-grounded MPLI construction.}
Source geometry is estimated once using frozen DA3 and reused across target states. For synthetic Scene58 data, renderer-provided source-camera intrinsics are rescaled to the geometry grid; real-image inference estimates both depth and intrinsics using DA3. Source and target positions are expressed in the same camera-space coordinate system and converted to the asymmetric MPLI conditions in Section~\ref{sec:mpli}. Target RGB observations and fixture masks provide supervision rather than inference-time geometry.

\paragraph{Continuous lighting trajectories.}
Each nine-state trajectory yields seven overlapping three-state windows. Training additionally uses reversed windows, whereas validation and testing retain the original order. Scene and layout families are partitioned into disjoint splits. Additional color and exposure trajectories increase photometric coverage. Detailed split statistics and data verification procedures are provided in the supplementary material.

\paragraph{Dataset statistics and preprocessing.}
Lumi-64K spans 64 indoor scenes rendered at 192~spp (47 training, 10 validation, and 7 held-out ILCBench test scenes), comprising 43,960 paired lighting-state entries (38,500 train, 3,150 val, 2,310 test) and 63,540 unified generation and editing task entries (49,500 train, 8,100 val, 5,940 test), further supplemented by compositional multi-light, wide-EV, selective on/off, and dense continuous-trajectory extensions (over 64K total supervision entries). Raw linear renders are retained and converted using a fixed display transformation:
\begin{equation}
 T(I)=\left(\frac{\operatorname{clip}(I,0,4)}4\right)^{1/2.2}.
 \label{eq:display}
\end{equation}
Transformed RGB observations are mapped to $[-1,1]$ for VAE encoding. Image metrics use display RGB in $[0,1]$, and MPLI uses the fixed normalization in Eq.~\eqref{eq:normalization}. Neither transformation applies per-state exposure or amplitude normalization.

%% file: sections/07_experiments.tex
\section{Experiments}

\label{sec:experiments}

We evaluate \method{} on individual lighting edits, successive control states, and compositional multi-light manipulation.

\begin{figure*}[!t]

\centering

\captionsetup{skip=2pt}

\begingroup\footnotesize

\noindent\makebox[\textwidth][l]{\hspace*{0.022\textwidth}\textbf{(a) Photometric Editing}}\par\vspace{2pt}

\includegraphics[width=\textwidth,trim=0 2bp 0 1bp,clip]{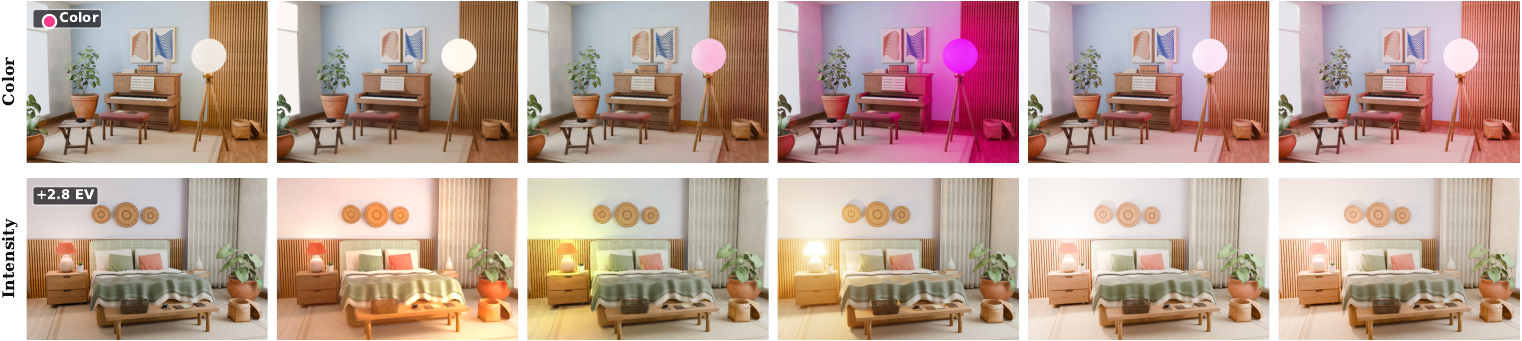}\par\nointerlineskip\vspace{1pt}

\noindent\makebox[\textwidth][c]{%

  \hspace*{0.022\textwidth}%

  \makebox[0.160\textwidth][c]{Input}\hfill

  \makebox[0.160\textwidth][c]{LuxRemix-SV}\hfill

  \makebox[0.160\textwidth][c]{LightMover}\hfill

  \makebox[0.160\textwidth][c]{Qwen-2511}\hfill

  \makebox[0.160\textwidth][c]{\textbf{Ours}}\hfill

  \makebox[0.160\textwidth][c]{Ground Truth}%

}\par\vspace{3pt}

\noindent\makebox[\textwidth][l]{\hspace*{0.022\textwidth}\textbf{(b) Spatial Relocation}}\par\vspace{2pt}

\includegraphics[width=\textwidth,trim=0 2bp 0 1bp,clip]{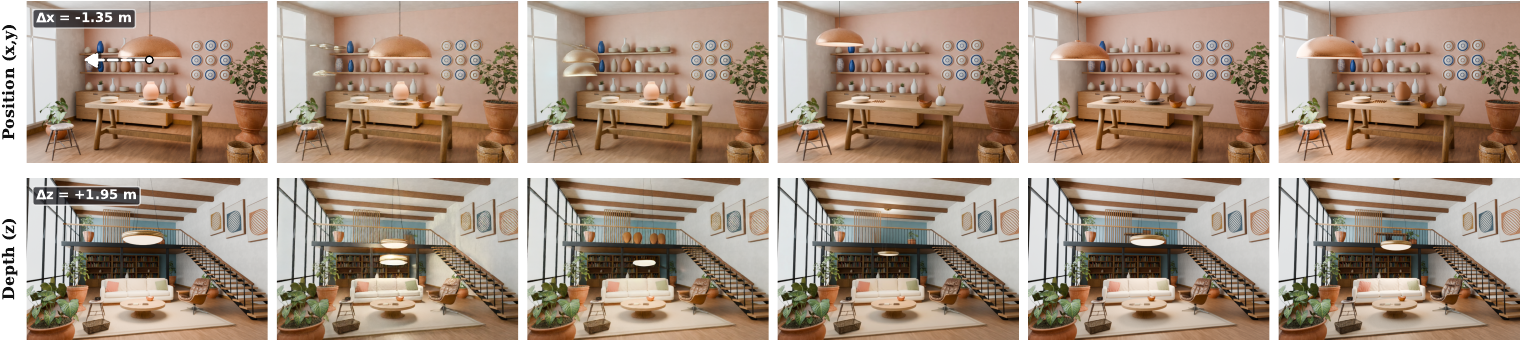}\par\nointerlineskip\vspace{1pt}

\noindent\makebox[\textwidth][c]{%

  \hspace*{0.022\textwidth}%

  \makebox[0.160\textwidth][c]{Input}\hfill

  \makebox[0.160\textwidth][c]{ObjectMover}\hfill

  \makebox[0.160\textwidth][c]{LightMover}\hfill

  \makebox[0.160\textwidth][c]{Qwen-2511}\hfill

  \makebox[0.160\textwidth][c]{\textbf{Ours}}\hfill

  \makebox[0.160\textwidth][c]{Ground Truth}%

}\par

\endgroup

\caption{\textbf{Qualitative comparison on native scene configurations.} (a) Photometric editing (color and intensity) compared with LuxRemix-SV~\cite{liang2026luxremix}, LightMover~\cite{zhou2026lightmover}, and Qwen-2511~\cite{qwenreport}; (b) spatial relocation (lateral position and depth push-back) compared with ObjectMover~\cite{yu2025objectmover}, LightMover~\cite{zhou2026lightmover}, and Qwen-2511~\cite{qwenreport}. All adapted baselines use Scene58-trained weights. Predictions are unchanged; display protocol and selection details are supplementary.}

\Description{Two-block six-column qualitative comparison showing (a) photometric color and intensity editing and (b) spatial lateral and depth relocation across task-specific and general baselines against Ours and Ground Truth.}

\label{fig:nativequalitative}

\end{figure*}

\begin{figure*}[!t]

\centering

\captionsetup{skip=2pt}

\begingroup\footnotesize

\noindent\makebox[\textwidth][l]{%

  \hspace*{0.0634\textwidth}%

  \makebox[0.1810\textwidth][c]{Input}\hfill

  \makebox[0.1810\textwidth][c]{LightMover}\hfill

  \makebox[0.1810\textwidth][c]{Cosmos}\hfill

  \makebox[0.1810\textwidth][c]{\textbf{Ours}}\hfill

  \makebox[0.1810\textwidth][c]{Ground Truth}%

}\par\nointerlineskip\vspace{2pt}

\endgroup

\includegraphics[width=\textwidth,trim=0 0 0 22.8bp,clip]{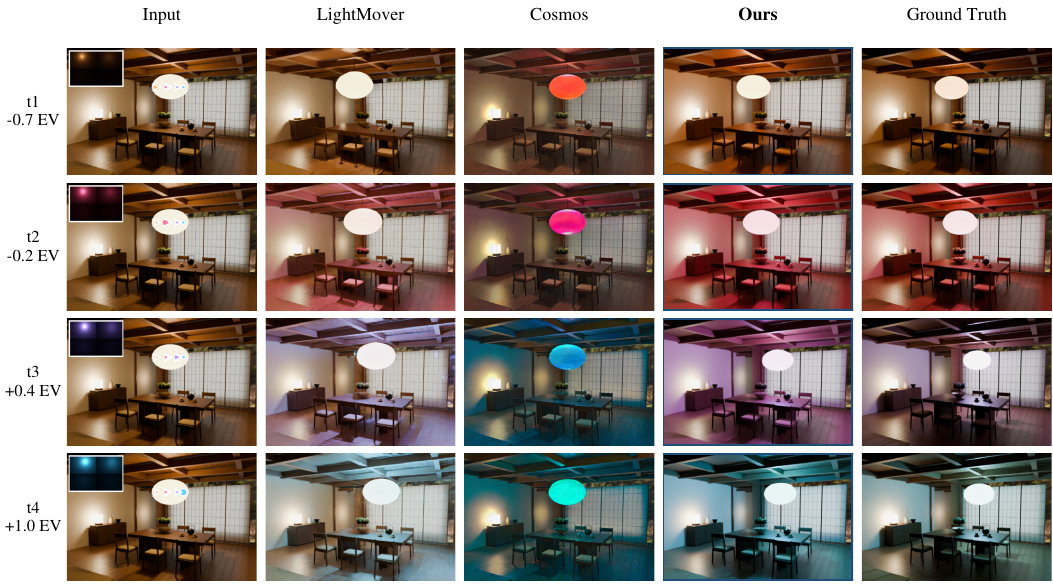}

\caption{\textbf{Qualitative comparison on continuous lighting editing.} Four ordered requests vary fixture position, color, and intensity simultaneously, comparing LightMover~\cite{zhou2026lightmover}, Cosmos~\cite{cosmos25report}, and \method{} against the corresponding ground-truth lighting states. Single-image methods use fixed-source inference with a shared seed within each method; Cosmos is conditioned on the source image and the continuous trajectory prompt.}

\Description{Four-row by five-column continuous compound lighting comparison showing Input, LightMover, Cosmos, Ours, and Ground Truth across four ordered timesteps with simultaneous fixture relocation, color shift, and exposure progression.}

\label{fig:continuous_comparison}

\end{figure*}

\input{sections/06_benchmark}

\subsection{Experimental Setup}

\paragraph{Implementation details.}

Our final model uses FLUX.2-klein-base-4B with rank-64 LoRA and frozen DA3 preprocessing. Unified generation and editing training is followed by free-space 3D relocation augmentation and continuous-control refinement (Base2k, Noise1500, and ROI1500), with 2k, 1.5k, and 1.5k updates, respectively. Further training details are supplementary.

\paragraph{Compared methods.}

We compare with Qwen-Image-Edit-2509 and Scene58-trained adaptations of LightMover, ObjectMover, and LuxRemix-SV. The latter three are adaptations, not the original authors' models. ObjectMover-style and LuxRemix-SV-style are evaluated on supported spatial and photometric subsets, respectively. Wan-Video and native Cosmos provide additional continuous-control baselines. All methods receive the same underlying lighting requests through their supported interfaces; MPLI additionally encodes source-side geometry. Target RGB, masks, and renderer geometry are withheld during inference. Continuous comparisons use ordered fixed-source requests rather than recursive editing. Detailed conditioning and aggregation protocols are supplementary.

\subsection{Comparison with Baselines}

\label{sec:singlecomparison}

\label{sec:continuouscomparison}

\paragraph{Unified lighting control improves editing accuracy.}

Table~\ref{tab:singlecomparison} shows that \method{} reduces overall control error by 37.1\% relative to LightMover-style while improving visual fidelity. The gain is particularly pronounced for photometric edits (52.9\% lower control error). Our method also achieves the lowest spatial control error, although LightMover-style attains lower spatial LPIPS. These results support unified spatial and photometric conditioning. Figure~\ref{fig:nativequalitative} illustrates differences in fixture placement and illumination distribution on selected support-constrained scenes.

\begin{table}[!tb]

\caption{\textbf{Quantitative comparison on ILCBench-Edit.} Panel A evaluates all five controls; Panels B and C evaluate matched spatial and photometric subsets. Ctrl. denotes normalized control error. Bold indicates the best reported result within each panel.}

\label{tab:singlecomparison}

\centering

\footnotesize

\setlength{\tabcolsep}{2.3pt}

\input{sections/edit_comparison_rows}

\end{table}

\paragraph{Explicit conditioning improves continuous control.}

On ILCBench-Continuous (Table~\ref{tab:continuouscomparison}), \method{} achieves higher visual fidelity and absolute control accuracy than the evaluated image and video editors. Relative to Wan-Video, control error and BCRE decrease by 58.5\% and 29.4\%, respectively, while full-trajectory observation coverage rises from 135/252 to 234/252. Figure~\ref{fig:continuous_comparison} illustrates successive compound spatial and photometric edits. Response scores are interpreted jointly with absolute accuracy, observation coverage, and visual fidelity.

\begin{table}[!tb]

\caption{\textbf{Quantitative comparison on ILCBench-Continuous.} Image metrics and Ctrl. cover 2,970 states; BCRE and Obs. cover 252 eligible trajectories. Obs. counts fully observed trajectories. Bold indicates the best reported result.}

\label{tab:continuouscomparison}

\centering

\footnotesize

\setlength{\tabcolsep}{1.0pt}

\input{sections/continuous_comparison_rows}

\end{table}

\subsection{Ablation Study}

\label{sec:ablation}

We examine unified training, spatial augmentation, and continuous-control refinement in Table~\ref{tab:coreablation}.

\paragraph{Unified training and spatial augmentation.}

\begin{figure}[!tb]

\centering

\captionsetup{skip=2pt}

\begingroup\footnotesize

\setlength{\tabcolsep}{0.7pt}

\begin{tabular}{@{}ccc@{}}

\includegraphics[width=.326\columnwidth,trim=0 0 328.4bp 0,clip]{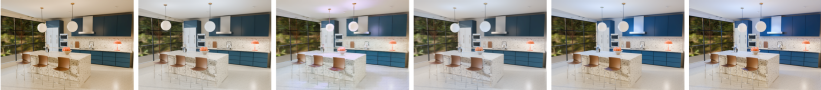}&

\includegraphics[width=.326\columnwidth,trim=65.68bp 0 262.72bp 0,clip]{figures/figure10.pdf}&

\includegraphics[width=.326\columnwidth,trim=131.36bp 0 197.04bp 0,clip]{figures/figure10.pdf}\\[-1pt]

Input & Edit-only SFT & Cosmos SFT\\[2pt]

\includegraphics[width=.326\columnwidth,trim=197.04bp 0 131.36bp 0,clip]{figures/figure10.pdf}&

\includegraphics[width=.326\columnwidth,trim=262.72bp 0 65.68bp 0,clip]{figures/figure10.pdf}&

\includegraphics[width=.326\columnwidth,trim=328.4bp 0 0 0,clip]{figures/figure10.pdf}\\[-1pt]

w/o Free-3D & \textbf{SFT + Free-3D} & Ground Truth
\end{tabular}
\endgroup
\vspace{-3pt}
\caption{\textbf{Qualitative comparison of training configurations.} Compound fixture relocation and photometric editing under the same request using the matched checkpoints evaluated in Table~\ref{tab:coreablation}: Edit-only SFT (8k), Unified SFT (Cosmos 8k, Scene58), w/o Free-3D (8k), and SFT + Free-3D (Base2k).}

\Description{Two-row six-panel comparison of Input, Edit-only SFT (8k), Unified SFT (Cosmos 8k), w/o Free-3D (8k), SFT + Free-3D (Base2k), and Ground Truth on a compound kitchen lighting edit.}

\label{fig:ablation_qual}

\end{figure}

Unified SFT with Free-3D achieves higher visual fidelity than edit-only SFT and unified SFT without Free-3D. The evaluated FLUX.2 training configuration also outperforms the Scene58-trained Cosmos variant in image fidelity. Figure~\ref{fig:ablation_qual} illustrates these differences on a compound lighting edit.

\paragraph{MPLI-guided noise initialization.}

Introducing lighting-dependent noise initialization improves visual fidelity and reduces observed-only CRE from 1.1574 to 1.0857, although BCRE increases slightly (0.5268 to 0.5307). Observed-only scores use method-specific valid subsets.

\paragraph{Fixture-region supervision.}

\begin{figure}[!tb]

\centering

\captionsetup{skip=2pt}

\includegraphics[width=.98\columnwidth]{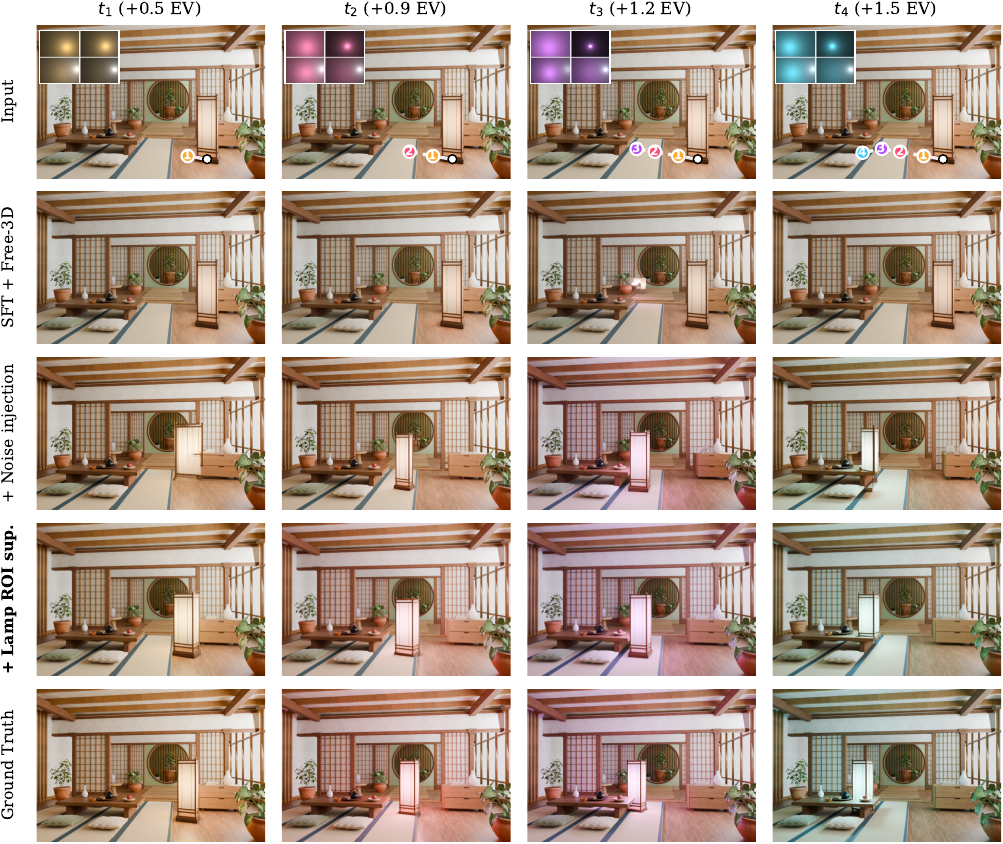}

\caption{\textbf{Continuous-control refinement.} Four successive compound requests across the Free-3D, noise-initialization, and fixture-region supervision configurations. Training mixtures also differ.}

\Description{Four successive requests compared across Free-3D, noise initialization, and fixture-region supervision configurations.}

\label{fig:ablation_continuous}

\end{figure}

Subsequent fixture-region supervision further improves reconstruction fidelity and yields the lowest BCRE (0.5099) among the evaluated variants. The complete recipe achieves the highest PSNR and lowest Edit LPIPS among the training variants (Figure~\ref{fig:ablation_continuous}). Because training exposure, data mixture, and sampling differ across stages, these comparisons support the complete recipe rather than isolate individual components.

\begin{table}[!tb]

\caption{\textbf{Training variants on ILCBench.} Obs. counts fully observed trajectories out of 252. The final three rows correspond to Base2k, Noise1500, and ROI1500; training exposure, data mixture, and sampling differ. Bold indicates the best reported result.}

\label{tab:coreablation}

\centering

\footnotesize

\setlength{\tabcolsep}{1.3pt}

\input{sections/core_ablation_rows}

\end{table}

\subsection{Applications and Generalization}

\label{sec:applications}

\label{sec:webqualitative}

\paragraph{Interactive single-fixture editing.}

Figure~\ref{fig:mpli_control}(a--c) demonstrates progressive spatial and photometric adjustments with coherent scene appearance.

\paragraph{Compositional lighting control.}

Through the additive MPLI formulation (Eq.~\eqref{eq:multilight}), our framework extends to scenes with multiple light sources, allowing their spatial and photometric properties to be manipulated jointly or independently. As shown in Figures~\ref{fig:teaser} and~\ref{fig:mpli_control}(d--f), LumiOmini supports both simultaneous lighting adjustments and selective activation or deactivation of individual fixtures while preserving the surrounding scene structure. Figure~\ref{fig:intro_vlm_comparison} further illustrates the benefits of spatially grounded control over general-purpose image editors. These results are evaluated qualitatively, with additional examples and comparison protocols provided in Supplementary Sec.~12.

\begin{figure}[!tb]
\centering
\captionsetup{skip=2pt}
\includegraphics[width=\linewidth]{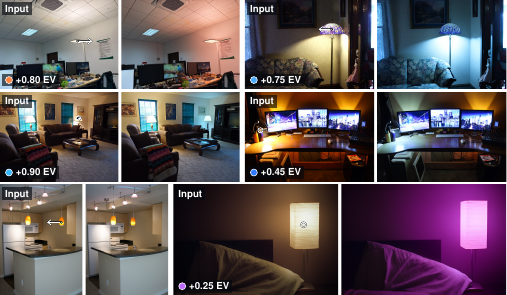}
\caption{\textbf{Lighting edits on real photographs.} Each input is followed by its output. Arrows connect light sources to requested targets. Rings mark stationary lights. Color swatches and EV values indicate target colors and intensity changes. Flickr credits in reading order, excluding the office photo (\href{https://creativecommons.org/licenses/by/2.0/}{CC BY 2.0}): \href{https://www.flickr.com/photos/22762294@N03/2212738479}{imagesbyferg}, \href{https://www.flickr.com/photos/40586164@N07/6793049577}{BFS Man}, \href{https://www.flickr.com/photos/42736403@N08/5439996103}{creecher94}, \href{https://www.flickr.com/photos/68422218@N00/467369899}{Nomadic Lana}, \href{https://www.flickr.com/photos/8687249@N03/5103679082}{benjaflynn}.}
\Description{The office lamp moves right and turns amber. The stained-glass lamp moves left and the living room lamp moves right, both turning blue. Desk lighting turns blue, the right kitchen pendant moves left, and the bedside lamp turns violet.}
\label{fig:realworld_gen}
\end{figure}

\paragraph{Real-image generalization.}
Figure~\ref{fig:realworld_gen} shows six photographs selected after varying edit requests and seeds. In the kitchen, the right pendant moves toward the left one. In the desk scene, the left side turns blue while the right stays warm. Fixture geometry and nearby surfaces can also change. Geometry errors, the unoccluded point-light approximation, and iterative sampling latency remain limitations. Inactive lights contribute zero fields, so relocating a fixture while keeping it off requires additional spatial conditioning. The small held-out set limits quantitative conclusions. Response metrics remain sensitive to observer noise and attribute eligibility; an idealized static response can score below our model, so BCRE alone does not establish dynamic following.

%% file: sections/06_benchmark.tex
\subsection{Benchmarks and Metrics}
\label{sec:benchmark}
\paragraph{Indoor Lighting Control Benchmark (ILCBench).}
ILCBench comprises 330 nine-state trajectories across seven held-out indoor scenes, covering lateral relocation, depth-wise relocation, color, intensity, and joint control. ILCBench-Edit evaluates four non-identity states per trajectory (1,320 edits), while ILCBench-Continuous evaluates all nine ordered states (2,970 states) to assess responses to successive requests.

\paragraph{Evaluation metrics.}
We assess control accuracy, continuous response, and visual fidelity. Control error (Ctrl.) measures normalized discrepancies in source-aligned fixture position, relative projected scale, and receiving-surface color and luminance. Predicted and reference scales use the same log bounding-box diagonal. Ctrl. retains the original unit failure penalty for compatibility. For trajectory $r$, the response error of attribute $k$ is
\begin{equation}
 e_{r,k}=\frac{\sum_{i=1}^{T-1}\|\Delta\widehat a_{i,k}-\Delta a^\star_{i,k}\|_k}
 {\sum_{i=1}^{T-1}\|\Delta a^\star_{i,k}\|_k+\epsilon_k}.
 \label{eq:response}
\end{equation}
Here $\Delta a$ denotes successive attribute changes and $\mathcal A_r$ includes attributes whose reference total variation exceeds a calibration-derived threshold $\epsilon_k$. We define bounded controlled response error (BCRE) as
\begin{equation}
 E_{\rm BCRE}(r)=\frac{1}{|\mathcal A_r|}\sum_{k\in\mathcal A_r}
 \begin{cases} e_{r,k}/(1+e_{r,k}),&\text{if fully observed},\\
 1,&\text{otherwise}.\end{cases}
 \label{eq:boundedresponse}
\end{equation}
The unit failure penalty exceeds every finite valid bounded error, preventing failures from improving BCRE on the fixed eligible set. We report BCRE on 252 eligible trajectories and Obs. as the number observed at all nine states. PSNR, SSIM, and LPIPS~\cite{zhang2018lpips} measure visual fidelity. Calibration, observed-only CRE, and protocol diagnostics are supplementary.

%% file: sections/edit_comparison_rows.tex
\begin{tabular}{@{}lrrrr@{}}
\toprule
Method & PSNR $\uparrow$ & SSIM $\uparrow$ & LPIPS $\downarrow$ & Ctrl. $\downarrow$\\
\midrule
\multicolumn{5}{l}{\textit{A. All five controls (1,320 edits)}}\\
LightMover-style~\cite{zhou2026lightmover} & 32.435 & 0.9544 & 0.0392 & 0.4400 \\
Qwen-Image-Edit-2509~\cite{qwenreport} & 15.764 & 0.6255 & 0.5875 & 1.7003 \\
\method & \textbf{35.180} & \textbf{0.9732} & \textbf{0.0335} & \textbf{0.2766} \\
\midrule
\multicolumn{5}{l}{\textit{B. Position controls (XY / depth, 528 edits)}}\\
ObjectMover-style~\cite{yu2025objectmover} & 30.038 & 0.9402 & 0.0453 & 0.4931 \\
LightMover-style~\cite{zhou2026lightmover} & 32.498 & 0.9550 & \textbf{0.0370} & 0.3883 \\
Qwen-Image-Edit-2509~\cite{qwenreport} & 15.768 & 0.6224 & 0.5946 & 1.6907 \\
\method & \textbf{32.790} & \textbf{0.9687} & 0.0410 & \textbf{0.2720} \\
\midrule
\multicolumn{5}{l}{\textit{C. Photometric controls (color / intensity, 528 edits)}}\\
LuxRemix-SV-style~\cite{liang2026luxremix} & 29.781 & 0.9131 & 0.1666 & 0.6253 \\
LightMover-style~\cite{zhou2026lightmover} & 33.401 & 0.9613 & 0.0340 & 0.4164 \\
Qwen-Image-Edit-2509~\cite{qwenreport} & 15.725 & 0.6283 & 0.5828 & 1.7847 \\
\method & \textbf{39.433} & \textbf{0.9841} & \textbf{0.0156} & \textbf{0.1963} \\
\bottomrule
\end{tabular}

%% file: sections/continuous_comparison_rows.tex
\begin{tabular}{@{}lrrrrrr@{}}
\toprule
Method & PSNR $\uparrow$ & SSIM $\uparrow$ & LPIPS $\downarrow$ & Ctrl. $\downarrow$ & BCRE $\downarrow$ & Obs.\\
\midrule
Qwen-2509~\cite{qwenreport} & 15.767 & 0.6252 & 0.5880 & 1.6909 & 0.8785 & 75/252\\
Wan-Video~\cite{wanreport} & 27.311 & 0.9215 & 0.1085 & 0.5420 & 0.7219 & 135/252\\
Cosmos (native)~\cite{cosmos25report} & 20.885 & 0.7425 & 0.3104 & 0.9784 & 0.8306 & 103/252\\
\method & \textbf{36.557} & \textbf{0.9766} & \textbf{0.0277} & \textbf{0.2248} & \textbf{0.5099} & \textbf{234/252}\\
\bottomrule
\end{tabular}

%% file: sections/core_ablation_rows.tex
\begin{tabular}{@{}lrrrrrr@{}}
\toprule
& \multicolumn{3}{c}{ILCBench-Edit} & \multicolumn{3}{c}{Continuous} \\
\cmidrule(lr){2-4}\cmidrule(lr){5-7}
Method Variant & PSNR $\uparrow$ & SSIM $\uparrow$ & LPIPS $\downarrow$ & PSNR $\uparrow$ & BCRE $\downarrow$ & Obs.\\
\midrule
Edit-only SFT & 32.325 & 0.9662 & 0.0405 & 33.010 & 0.5620 & 235\\
Unified SFT (Cosmos) & 27.158 & 0.9046 & 0.1425 & 27.724 & 0.7857 & 141\\
\midrule
Unified SFT (w/o Free-3D) & 28.482 & 0.9301 & 0.0888 & 29.475 & 0.5847 & \textbf{244}\\
Unified SFT (+ Free-3D) & 33.776 & 0.9710 & 0.0397 & 34.894 & 0.5268 & 228\\
$+$ MPLI-guided Noise Init. & 34.458 & 0.9712 & 0.0363 & 35.876 & 0.5307 & 230\\
$+$ Fixture-region Sup. (Ours) & \textbf{35.180} & \textbf{0.9732} & \textbf{0.0335} & \textbf{36.557} & \textbf{0.5099} & 234\\
\bottomrule
\end{tabular}

%% file: sections/08_discussion.tex
\section{Conclusion}
We presented \method{}, a unified framework for spatially grounded interactive lighting editing from a single indoor image. MPLI unifies spatial and photometric controls, while joint generation and editing training establishes field-to-appearance correspondence. MPLI-Aware Continuous Control Training refines responses to successive lighting states and mitigates fixture appearance drift. We also introduced Lumi-64K and ILCBench for structured supervision and evaluation. Experiments demonstrate accurate lighting manipulation, high visual fidelity, and consistent responses to successive adjustments.